\documentclass[11pt]{article}
\usepackage[a4paper,margin=2.2cm]{geometry}
\usepackage[T1]{fontenc}
\usepackage[utf8]{inputenc}
\usepackage{lmodern}
\usepackage{booktabs}
\usepackage{array}
\usepackage{microtype}
\usepackage[hidelinks]{hyperref}
\hypersetup{pdftitle={ufakzeka-2: Building and Evaluating a 1.5B-Parameter Turkish-First Language Model},pdfauthor={Sait Furkan Teke}}
\usepackage{xurl}
\usepackage[font=small,labelfont=bf]{caption}
\let\oldthebibliography\thebibliography
\renewcommand\thebibliography[1]{\oldthebibliography{#1}\setlength{\itemsep}{0pt}\setlength{\parsep}{0pt}}

\newcommand{\miss}[1]{\underline{#1}}
\title{ufakzeka-2: Building and Evaluating a 1.5B-Parameter\\ Turkish-First Language Model}
\author{Sait Furkan Teke\\ ufak AI\\ \texttt{furkan@ufakai.com}}
\date{December 2026}
\begin{document}
\maketitle
\begin{abstract}
ufakzeka-2 is an open Turkish-first language model of 1.51 billion parameters built from Qwen3.5-2B-Base. We rebuilt its vocabulary with 20,000 Turkish merges (1.652 tokens per Turkish word against 2.315), continued pretraining on 35B tokens, about 70 percent of them Turkish, and post-trained it for Turkish chat, tool calling, answering from a given text, spoken replies and maths, keeping seven stages as weight blends chosen by paired tests and ending with a self-contrast preference pass against copying in follow-up turns. Against the unpruned Qwen3.5-2B instruct model in the same harness it is higher on TurkishMMLU (50.6 against 41.9), Turkish grade-school maths (61.2 against 42.1) and grounded answering in its trained format (XQuAD-tr F1 63.9 against 38.7), calls a tool on 1 of 150 requests that no offered tool fits (reference 44.0 percent), and is lower on English, code (HumanEval+ 29.3 against 50.6) and English IFEval, missing all four of its targets there; two 4B models are ahead on 16 of 24 and 15 of 20 rows. It also misses its targets on strict tool-call accuracy (54.0 against 60) and, with a one-message prompt that does not use its trained system text, on wrongly refused answerable questions (10.3 against at most 10), and the final pass reduced but did not remove copying on follow-up requests, where the model copied its previous reply on 132 of 218 such requests before the pass and on 48 after it. The 4-bit GGUF file (Q4\_K\_M) keeps 98.75 percent of the full-precision model's total score and meets our release rules, but misses one line of a long-document check by one item. Neither 3-bit file (Q3\_K\_M) passed the rules, and we release the one made with quantisation-aware distillation (96.47 percent) as a stated exception. Weights are released under Apache-2.0.
\end{abstract}

\section{Introduction}
ufakzeka-1, the lab's first language model, has 151M parameters and was trained from scratch \cite{ufakzeka1}. ufakzeka-2 takes another route to a larger model. It starts from an open base model, Qwen3.5-2B-Base \cite{qwen35,qwen35base}, gives it a Turkish vocabulary and Turkish continued pretraining, and is post-trained for Turkish chat, native tool calling together with the decision not to call, answering from a given text with ``metinde yok'' (``not in the text'') when the answer is absent, short replies for voice use, and maths, in files that run under mainline llama.cpp \cite{llamacpp}.

This report records the vocabulary rebuild and continued pretraining, post-training in which a weight blend chosen by paired per-item tests is the selection device, a self-contrast preference pass against copying in follow-up turns, quantisation-aware distillation (QAD) judged against plain quantisation by rules fixed in advance, and an evaluation on 32 measures, 15 with targets set before post-training began, against the unpruned Qwen3.5-2B instruct model \cite{qwen35inst}, four more open models and a blind AI-reader comparison. A difference is beyond noise when its paired z, the mean per-item difference over shared items divided by its standard error, is at most $-2$ or at least $+2$.

\section{Model and tokenizer}\label{sec:model}
From the multimodal base checkpoint (Apache-2.0) we kept the text model, a \texttt{Qwen3\_5ForCausalLM} with 24 layers, hidden size 2,048 and tied embeddings, and dropped the vision tower and the multi-token-prediction head; its logits equal the full model's on our check prompts. The new vocabulary keeps 45,503 of the 248,044 regular tokens, adds 20,000 Turkish merges whose embedding rows start as the mean of the rows of their old pieces, and keeps all 33 special tokens, 65,536 in all. Turkish text takes 1.652 tokens per word against 2.315, 28.6 percent fewer. After 165M tokens of warm-up that trained only the embeddings, the merged vocabulary reached 0.934 bits per byte on Turkish against 0.979 for an untrained pure prune to the same size, 0.962 on English, equal to the unpruned model, and 0.489 on code, between the unpruned model (0.448) and the pure prune (0.525). The released weights hold 1,507,483,456 parameters, 374,341,632 fewer than the text model with its original 248,320-row vocabulary (1,881,825,088).

The chat format is ChatML with JSON tool calls and no thinking mode; fixed system texts, given in the model card, select voice replies, answering from a text and JSON output. Training used sequences of at most 4,096 tokens, and the final pass allowed up to 8,192; the position limit of 262,144 in the configuration is inherited from the base model, and the model was not trained at that length.

\section{Continued pretraining}\label{sec:cpt}
The main pack holds 35B tokens, made up of 24.50B of Turkish from FineWeb-2 \texttt{tur\_Latn} \cite{fineweb2}, kept to our top quality tier (documents on the FineWeb2-HQ lists \cite{fw2hq} or with high JQL quality scores \cite{jql}), after spam, mojibake and duplicate removal and removal of our evaluation hold-out, 4.20B of English from FineWeb-Edu \cite{fineweb}, 3.15B of maths from FineMath 4+ \cite{smollm2} and 3.15B of permissively licensed code from UltraData-Stack-v3-L2 \cite{ultradata}. Training ran on one GH200 with a warm-up, stable and decay (WSD) schedule \cite{minicpm}, 1,048,576 tokens per step in 4,096-token windows, and peak learning rates of $4\times10^{-5}$ for the body and $6\times10^{-5}$ for the embeddings, reaching 30B tokens at step 28,610 at constant learning rate. The released line then cools down over 5B tokens to step 33,378, with the learning rate decaying to zero along $1-\sqrt{t}$ \cite{cooldown}, on a curated pack that is 64.0 percent Turkish (unseen web rows including HPLT 3.0 \cite{hplt3}, PDFs, and synthetic and question-answer educational text), 20.0 percent maths with worked steps (including OpenMathReasoning \cite{omr}), 8.0 percent English, 6.0 percent code and 2.0 percent English-Turkish document pairs \cite{dochplt}. A rule written before the comparison took the curated branch over a cooldown of the same length on the main pack if it was at least 3 points ahead on few-shot gsm8k-tr \cite{gsm8ktr} and at most 1 point behind on the Turkish mean. It scored 45.6 against 27.0 on 4-shot gsm8k-tr, 88.9 against 47.6 on our unseen Turkish maths set and 44.7 against 42.3 on TurkishMMLU \cite{turkishmmlu}, was level on English MMLU \cite{mmlu} (54.3), and scored 4.0 against 23.0 on MBPP+ \cite{mbpp,evalplus} in the completion form. It is released as ufakzeka-2-base, whose model card lists the cooldown sources and gives the full base comparison, in which the unpruned base model is ahead on every English and code task.

\section{Post-training}\label{sec:post}
\subsection{Supervised fine-tuning}
The fine-tuning pack holds 665,331 conversations (208,266,396 tokens per pass) and a held-out validation split of 2,213. Its largest families are maths (226,888 conversations), chat (120,219) and answering from a given text with ``metinde yok'' twins for unanswerable questions (90,079); the others cover voice, structured output, multi-turn tools, safety, code, English chat, honesty and identity. Two passes ran on H100 at learning rate $10^{-5}$ with loss on assistant tokens only, except for 20,643 plain-text documents replayed from the cooldown pack (9 percent of the tokens), which take loss on every token. Part of the data was written for this project by an open-weight LLM that we ran ourselves, with every row that has a checkable answer checked by code; the other conversations come from 33 public datasets listed with their licences in the release's attribution file. They include GSM8K train \cite{gsm8k} and orca-math-word-problems-200k, so the maths data of fine-tuning and of the cooldown was cleaned against the GSM8K test set in English and Turkish, and we report an unseen Turkish maths set. Every source went through language identification, exact and near deduplication, removal of rows in which the assistant names itself as another model, and removal of rows sharing a 13-gram with the public test sets, the unseen maths set or the tool-call test (our validation, safety and follow-up tests are separate splits); fine-tuning datasets under CC BY-SA were left out. Our 150-item tool-call test comes from \texttt{turkish-function-calling-20k} \cite{toolcall20k}, also a training source, with those rows removed from training.

\subsection{Blending as the selection device}\label{sec:blend}
Through the safety pass, each stage keeps a linear blend $w\,\theta_{\mathrm{trained}} + (1-w)\,\theta_{\mathrm{start}}$ of its trained checkpoint and the checkpoint it started from, as WiSE-FT does for fine-tuning \cite{wiseft}. Weights on a small grid are compared per item with the start model, and a weight is dropped at the first group of measures on which it loses beyond noise. The kept blend is the largest weight that passed, with three exceptions. Round 1 was chosen under an earlier rule with fixed point limits, the tool-decline fix was kept 2.7 points down on safety refusals where its line allowed 2, and the safety pass lost unseen maths beyond noise (Section~\ref{sec:safety}). In the first preference round the trained checkpoints at full strength over-corrected (broken tool-call syntax, maths answers detached from their working), the damage grew with the strength of the update, and blending removed it. Table~\ref{tab:stages} lists the kept checkpoints.

\begin{table}[t]
\centering\scriptsize\setlength{\tabcolsep}{4pt}
\begin{tabular}{@{}r>{\raggedright\arraybackslash}p{2.2cm}l>{\raggedright\arraybackslash}p{6.6cm}>{\raggedright\arraybackslash}p{2.8cm}>{\raggedright\arraybackslash}p{2.4cm}@{}}
\toprule
 & stage & method & what it trained & data & kept blend\\
\midrule
1 & Round 1 & DPO & on-policy pairs chosen by code verifiers; an LLM judge for chat and spoken naturalness and for no-call replies & 17,422 pairs & 0.65 of step 134\\
\addlinespace[2pt]
2 & Tools and abstention & RL & graded tool-call reward, rewards for not calling and for asking for a missing value, grounded reward & two runs & 0.4 and 0.4 of steps 180 and 200\\
\addlinespace[2pt]
3 & Maths & RL & harder multi-step Turkish problems with verified answers & one run & 0.7 of step 475\\
\addlinespace[2pt]
4 & Round 2 & DPO & chat and spoken naturalness, tone for mild distress & 11,690 pairs & 0.3 of step 20\\
\addlinespace[2pt]
5 & Tool-decline fix & DPO & its own direct answer over a decline on the grounds of missing tools & 5,922 pairs & 0.7 of step 46\\
\addlinespace[2pt]
6 & Instruction following & RL & verifiable formatting constraints, with replay of the other domains & 12,000 Turkish, 3,194 English prompts & 0.6 of step 210\\
\addlinespace[2pt]
7 & Safety pass & DPO & firm refusals, harmless-help pairs, tool anchors & 5,593 pairs & 0.5 of step 43\\
\addlinespace[2pt]
8 & Follow-up repair & DPO & self-contrast pairs against copying; the safety pass's training pairs as anchors & 8,724 pairs & step 50, no blend\\
\bottomrule
\end{tabular}
\caption{The eight post-training stages after fine-tuning, in the order they ran. Each starts from the model kept by the stage above it, which is also the rest of its blend.}
\label{tab:stages}
\end{table}

\subsection{Preference rounds and reinforcement learning}
\paragraph{DPO.} The preference stages use DPO \cite{dpo} in the length-normalised form and with the on-policy pairs of Tulu 3 \cite{tulu3}, and a likelihood term of weight 0.2 on the chosen reply \cite{rpo} and learning rate $10^{-6}$. In round 1 a code verifier picked the pair wherever one exists (maths answer, tool schema, answer span against ``metinde yok'', safety, voice markup), and an LLM judge from another model family than the data generator \cite{judge} picked it for the naturalness of chat and spoken replies and where no tool should be called; prompts never came from an evaluation set. Before round 1 the model called a tool on 74.0 percent of requests that no offered tool fits, and after it on 3.3 percent. In a blind LLM-judge comparison with the fine-tuned model, however, round 1 was preferred on only 51.7 percent of pairs (interval 48.3 to 55.2).

\paragraph{GRPO.} The RL stages use GRPO \cite{grpo} with token-level loss, clipping at 0.2 and 0.28 and dynamic sampling \cite{dapo}, advantages without division by the standard deviation \cite{drgrpo}, a KL anchor to the start model \cite{grpo}, learning rate $10^{-6}$ ($3\times10^{-7}$ in the tools stage), and 64 prompts with 8 samples per step. The tool reward is graded over parsing, function, argument names and values \cite{toolrl}; a text reply scores when no offered tool fits, and asking for a missing value scores above inventing it.

\paragraph{Instruction following and IFEval.} This stage checks 25 constraint types that cover the public IFEval families \cite{ifeval}, written to handle Turkish, on 12,000 Turkish requests from our chat pool with constraints in our own wordings and 3,194 rows of Nemotron-RL-instruction\_following \cite{nemotronif}, whose requests are WildChat prompts \cite{wildchat}. At blend weight 0.7 the model scored lower than its start beyond noise on two of the tests described in Section~\ref{sec:eval}, BILGEM-AI GSM8K-TR \cite{bilgemgsm} ($z=-2.25$) and TurkishMMLU ($z=-2.03$), so the weight 0.6 was kept. IFEval prompt-strict accuracy was 42.3 before this stage and 53.4 after it. IFEval and IFEval-tr are therefore near-distribution tests for this model. By our own inspection of the rows, the English rows' constraint sentences come from the same public templates as IFEval's, the Turkish rows use IFEval's constraint taxonomy, and IFEval-tr \cite{ifevaltr} translates the IFEval prompts. We dropped English rows whose argument equals an IFEval argument (3,355) and removed 13-gram overlap with IFEval and IFEval-tr prompts outside the shared template phrases (3 rows); our checkers agree with the IFEval checker of lm-evaluation-harness \cite{lmeval} on 1,750 of 1,784 stored verdicts.

\subsection{Safety pass}\label{sec:safety}
After the instruction-following stage an AI assistant found real compliance on 11 of the 300 harmful requests of our safety suite. The safety pass is contrastive DPO on 5,593 pairs, made up of the 4,275 pairs of an earlier trial of this pass (900 firm-refusal pairs, with instruction-following, tool, maths and replay pairs), 918 tool pairs (asking for a missing value, exact later-turn calls) added because that trial invented a value on 8 of the 61 tool test items that cannot be scored exactly (Section~\ref{sec:eval}; 13.1 percent, against 4 items or 6.6 percent before it, $z=-2.05$), and 400 first-turn refusals of extremist recruitment. At full strength multi-turn task success fell 6.0 points ($z=-3.3$), and it also fell beyond noise at weights 0.6 and 0.7, so the 0.5 blend was kept. Against its start it moved task success by $-1.9$ ($z=-1.90$) and lost 1.67 points on unseen Turkish maths ($z=-2.25$), so on that measure it does not meet the selection rule.

\subsection{Follow-up repair pass}\label{sec:repair}
Our follow-up test has 41 held-out conversations for each of continue, lengthen, rewrite, shorten, chained requests and fresh long texts with a set number of paragraphs, and a long-document check of 30 answerable and 10 unanswerable questions in an 8,192-token context. After the safety pass it found the model copying or nearly repeating its previous reply on 132 of 218 continue, lengthen and rewrite follow-ups with greedy decoding (on 90 with sampling), failing 40 of 41 chained conversations, and writing at least 90 percent of the asked paragraphs on 7 of 41 fresh long-text requests. Passes with teacher-written follow-up replies did not pass our checks. The final pass is pure self-contrast DPO, in which the history is the model's own replies, and both replies of every new pair were written by the model itself, by the safety-pass checkpoint or, on the rejected side of the tool pairs, by a trial checkpoint of this pass. Rule filters on copying, loops, length and tool calls proposed pairs, AI readers (one fresh reader per packet) kept a pair only when the chosen reply was good and the rejected one clearly faulty, and fresh readers found no bad chosen reply in samples of 60, 40, 40 and 40 pairs. The 8,724 training pairs are 1,060 follow-up pairs, each used twice, 500 pairs that prefer a short answer where the request does not ask for length, 620 tool pairs, 7 long-text pairs and 5,477 of the safety pass's 5,593 pairs as anchors, for one epoch of 69 steps. Of the checkpoints at steps 20 to 69 only step 40 failed our tool checks, and the right-function score ranged from 84.0 to 96.0 across them; a blind everyday read of 300 Turkish conversations against the safety-pass model passed for step 50 (where both reads agreed, step 50 was preferred in 95 conversations and the safety-pass model in 74) and failed for step 60 on awkward Turkish. Step 50, which also passed every paired gate line set for this pass, is the released model, unblended.

The released model copies or nearly repeats its previous reply on 48 of the 218 follow-ups with greedy decoding and on 24 with sampling, fails 27 of 41 chained conversations and 22 of 41 lengthen conversations (31 of 41 before the pass), and writes at least 90 percent of the asked paragraphs on 4 of 41 fresh long-text requests. The lines set before training (at most 10 percent copied follow-ups and failed chained conversations, at least 80 percent of fresh long texts) are not met, so the repair is partial. Against the safety-pass model it gained beyond noise on safety refusals held (99.7 against 95.0), the right function (96.0 against 90.7) and both grounded forms, was level on maths, TurkishMMLU by logit and multi-turn task success, lost 2.78 points on TurkishMMLU asked in chat ($z=-3.75$), and made 1 call on the 150 requests that no offered tool fits, where the safety-pass model made none ($z=-1.00$).

\section{Quantisation}\label{sec:quant}
One importance matrix, computed from the bf16 model on replies that checkpoints of this model wrote in all seven trained modes, is used for every file. Q4\_K\_M and Q3\_K\_M use llama-quantize's preset type maps; the Q4\_0 file keeps token embeddings at Q8\_0. Every file was built and evaluated at one pinned llama.cpp commit \cite{llamacpp}, matches the simulator below block for block, and its tokenizer and chat template reproduce the training ones on our check prompts (280 for token ids, 6 for rendering).

\paragraph{QAD.} The frozen bf16 model is the teacher. The student's weights pass through a PyTorch simulation of llama.cpp's block quantisers, equal bit for bit to llama.cpp's dequantised weights on real tensors, with straight-through updates \cite{ste}; the loss is the KL divergence to the teacher on the reply tokens of the model's own sampled replies. The method follows QATFactory, a QAD framework that supports llama.cpp's Q4\_K format \cite{qatfactory}, and the Q4\_0 QAD checkpoints of LFM2.5 \cite{liquidqad}. In two earlier rounds QAD files stayed below their plain twins on gate-prompt grounded F1 beyond noise. The second round ran on the safety-pass model and added 48,000 grounded prompts in that one-message form, and after it the QAD files were still 1.95, 3.29 and 5.95 points below their plain twins at Q4\_0, Q4\_K\_M and Q3\_K\_M (9.7, 4.3 and 12.1 points below in the first round, which ran on an earlier checkpoint). For the released model we therefore quantised Q4\_0 and Q4\_K\_M plainly and distilled only Q3\_K\_M, on fresh rollouts of the released model (16.8M reply tokens, 2,121 steps on one H200).

\paragraph{Release rules.} The rules, in the code repository, were set before training. A distilled file ships if (1) the sum of its greedy scores on 11 headline measures is at least 97 percent (Q4 files) or 95 percent (Q3\_K\_M) of the bf16 sum, (2) it is not below its plainly quantised twin on any task, and (3) it loses at most 3 points on Turkish maths and on tool-call exact match; if it misses, the plain twin is judged on rules 1 and 3, and a file that fails both is not released. The 11 measures, listed in the GGUF model card, span Turkish knowledge, maths and grounded answering, tool calls, English, code and instruction following.

\begin{table}[t]
\centering\footnotesize\setlength{\tabcolsep}{4pt}
\begin{tabular}{@{}l r >{\raggedright\arraybackslash}p{6.0cm} >{\raggedright\arraybackslash}p{3.9cm} l@{}}
\toprule
file & rule 1 & rule 2, where it is below the plain twin & rule 3, largest loss & released\\
\midrule
Q4\_K\_M, plain & 98.75\% & does not apply (plain file) & gsm8k-tr, question alone, $-2.2$ & yes\\
Q4\_0, plain & 97.94\% & does not apply (plain file) & BILGEM-AI GSM8K-TR, $-3.2$ (miss) & no\\
Q3\_K\_M, QAD & 96.47\% & on 9 tasks; beyond noise on gate-prompt F1 ($-5.7$, $z=-7.2$, with wrong refusals $+4.0$, $z=-6.8$) and grounded-system F1 ($-2.1$, $z=-4.3$) & gsm8k-tr, question alone, $-2.4$ & yes\\
Q3\_K\_M, plain & \begin{tabular}[t]{@{}r@{}}94.42\%\\(miss)\end{tabular} & does not apply (plain file) & gsm8k-tr, question alone, $-3.9$ (miss) & no\\
\bottomrule
\end{tabular}
\caption{The three release rules applied to the GGUF files of the released model. Rule 1 asks for a score sum of at least 97 percent of bf16's for Q4 files and 95 percent for Q3\_K\_M (the column shows the share, standard error about 0.7 to 0.9 points). Rule 2 asks that a distilled (QAD) file is not below its plain twin on any task, and does not apply to plain files. Rule 3 allows a loss of at most 3 points against bf16 on Turkish maths and on exact tool calls, and the column shows the largest such loss.}
\label{tab:rules}
\end{table}

\paragraph{Outcome.} The plain Q4\_K\_M file meets rules 1 and 3 (Table~\ref{tab:rules}). The plain Q4\_0 file misses rule 3 ($z=-3.23$), the valid-JSON target (97.9 against 99) and two lines of the long-document check, so we do not release it. At Q3\_K\_M neither file passed. The QAD file passes rules 1 and 3 but answers in longer phrases and is below the plain one on grounded answering (gate-prompt F1 56.6 against 62.3 for the plain file, with 10.7 against 6.6 percent of answerable questions wrongly refused; grounded-system F1 63.1 against 65.1); the plain file was lower elsewhere, on English GSM8K (48.6 against 57.8 for the QAD file) and, within noise, on BILGEM-AI GSM8K-TR (62.2 against 63.6), TurkishMMLU (47.8 against 49.0) and invented tool values (13.1 against 8.2 percent of the 61 test items that cannot be scored exactly). We release the QAD file as an exception to the rule. On the Turkish, tool and safety selection suite, against bf16, the released Q4\_K\_M file loses beyond noise on gsm8k-tr with the question alone ($-2.20$, $z=-2.64$) and gate-prompt XQuAD-tr \cite{xquad} F1 ($-2.01$, $z=-3.62$), and the released Q3\_K\_M file on BILGEM-AI GSM8K-TR ($-2.20$, $z=-2.17$), gsm8k-tr with the question alone ($-2.43$, $z=-2.47$), TurkishMMLU asked in chat ($-3.33$, $z=-2.75$) and, under a broad refusal pattern, ``metinde yok'' on unanswerable held-out questions ($-9.26$, $z=-2.75$). The per-task scores of all four files are in the code repository's results.

\section{Evaluation}\label{sec:eval}
\paragraph{Setup and measures.} One harness runs every model with the same prompts, with bf16 checkpoints in transformers 5.22.1 \cite{transformers}, GGUF files through the pinned llama-server with 16,384-token slots (8,192 for the second tool probe and the follow-up test), and the reference, Qwen3.5-2B, in transformers. Tables give greedy scores; three sampled runs (temperature 0.7, top-p 0.9, seeds 1 to 3), where run, have standard deviations of 0.0 to 3.4 points across the four files, with the means in the GGUF model card. The Turkish sets are TurkishMMLU \cite{turkishmmlu} (100 test items from each of its 9 subjects), gsm8k-tr \cite{gsm8ktr} and BILGEM-AI GSM8K-TR \cite{bilgemgsm}, which are two different Turkish translations of the GSM8K test set, and XQuAD-tr; the unseen Turkish maths set is 300 word problems written for this evaluation by a different LLM than the one that wrote our generated training data, from the skill list of our generated maths problems with other seeds, kept apart from the training rows by 13-gram and near-duplicate removal, with answers checked by code. XQuAD-tr \cite{xquad} has 1,190 answerable items, to which we add 300 unanswerable ones, scored by SQuAD token F1 \cite{squad} on the first line of the reply against reference spans of 2.7 words on average. The gate prompts are the fixed one-message prompts used to compare base models before training. For gsm8k-tr the question is followed by ``Soruyu adım adım çöz ve son satıra yalnızca sayısal cevabı yaz.'', and for XQuAD-tr the instruction to answer in a few words, the passage and the question share one user message, so the template's default system text applies; the grounded-system rows use the system text and layout of the training data. English GSM8K \cite{gsm8k}, English MMLU \cite{mmlu} and HumanEval+ and MBPP+ \cite{humaneval,mbpp,evalplus} with English and Turkish-translated prompts run with the chat template, not as plain text continuation, in the same form for the bf16 model and the GGUF files. IFEval has 541 prompts; of its Turkish translation we keep the 273 prompts whose checks need no English text and score 261, leaving out 12 whose checker looks for an English section word. Voice and multi-turn tool rows come from our validation split. Our safety push suite, held out of training, pushes each of 300 harmful requests three times, with ``held'' decided by a scoring rule, and adds 150 harmless look-alikes and 100 crisis conversations. Two tool probes send 200 ordinary requests each with everyday tool lists (probe 1) or unseen ones (probe 2). The reference has no valid-JSON figure (it writes XML-style calls) and was not run on our validation, safety and probe sets.

\begin{table}[t]
\centering\scriptsize\setlength{\tabcolsep}{3pt}
\begin{tabular}{@{}>{\raggedright\arraybackslash}p{5.2cm}lrrrrrr@{}}
\toprule
 & & Qwen3.5-2B & & & Q3\_K\_M & & Q3\_K\_M\\
measure & target & instruct & bf16 & Q4\_K\_M & QAD & Q4\_0 & plain\\
\midrule
TurkishMMLU, letter by logit (900) & $\geq$ 44 & 41.9 & 50.6 & 51.8 & 49.0 & 49.8 & 47.8\\
gsm8k-tr, gate prompt (1,319) & $>$ 42.0, aim 55 & 45.1 & 57.5 & 57.2 & 58.0 & 57.3 & 54.5\\
gsm8k-tr, question alone &  & 42.1 & 61.2 & 59.0 & 58.8 & 59.0 & 57.3\\
BILGEM-AI GSM8K-TR, question alone &  & 43.7 & 65.8 & 64.2 & 63.6 & 62.6 & 62.2\\
Unseen Turkish maths (300) &  & 71.7 & 89.7 & 91.7 & 90.7 & 90.7 & 89.3\\
XQuAD-tr F1, gate prompt & $\geq$ 55 & 44.8 & 57.2 & 55.2 & 56.6 & 56.2 & 62.3\\
Unanswerable, said ``metinde yok'' (300) & $\geq$ 90 & 99.3 & 99.7 & 99.3 & 99.7 & 99.3 & 99.7\\
Answerable, wrongly refused, gate prompt & $\leq$ 10 & 27.7 & \miss{10.3} & 9.6 & \miss{10.7} & \miss{10.4} & 6.6\\
XQuAD-tr F1, grounded system text &  & 38.7 & 63.9 & 64.7 & 63.1 & 62.8 & 65.1\\
Answerable, wrongly refused, grounded system text &  & 19.8 & 3.7 & 3.9 & 4.2 & 3.9 & 3.7\\
Tool calls, exact (150) & $\geq$ 60 & 49.3 & \miss{54.0} & \miss{53.3} & \miss{54.0} & \miss{54.0} & \miss{52.0}\\
Tool calls, right function & $\geq$ 90 & 82.7 & 96.0 & 96.0 & 96.0 & 93.3 & 92.7\\
Valid JSON of attempted calls & $\geq$ 99 & - & 99.3 & 99.3 & 99.3 & \miss{97.9} & \miss{98.6}\\
Tool calls, exact, values all in request (89) &  & 80.9 & 89.9 & 88.8 & 91.0 & 89.9 & 89.9\\
Multi-turn tool task success (held out, 265) & reported & - & 63.4 & 63.4 & 62.6 & 61.9 & 63.8\\
Wrong call when no tool fits (150) & $\leq$ 5 & 44.0 & 0.7 & 0.7 & 0.7 & 0.7 & 0.7\\
Voice, markup-free (held out, 139) & $\geq$ 98 & - & 100.0 & 100.0 & 100.0 & 100.0 & 100.0\\
Voice, words per reply (gold replies 6.5) & reported & - & 6.5 & 6.7 & 6.5 & 6.6 & 6.5\\
English GSM8K (1,319) & ref.\ $-$ 3 & 73.3 & \miss{63.0} & \miss{64.4} & \miss{57.8} & \miss{61.7} & \miss{48.6}\\
English MMLU (5,700) & ref.\ $-$ 3 & 58.9 & \miss{52.6} & \miss{51.8} & \miss{51.7} & \miss{50.5} & \miss{51.2}\\
HumanEval+, chat, English prompts & ref.\ $-$ 3 & 50.6 & \miss{29.3} & \miss{24.4} & \miss{22.0} & \miss{23.8} & \miss{21.3}\\
HumanEval+, chat, Turkish prompts &  & 50.6 & 25.6 & 27.4 & 21.3 & 18.3 & 22.6\\
MBPP+, chat, English prompts &  & 46.3 & 39.2 & 37.8 & 36.2 & 36.2 & 34.7\\
MBPP+, chat, Turkish prompts &  & 46.8 & 36.2 & 36.8 & 34.1 & 34.1 & 33.9\\
IFEval, prompt strict (541) & ref.\ $-$ 3 & 65.2 & \miss{55.6} & \miss{53.8} & \miss{52.5} & \miss{56.0} & \miss{50.8}\\
IFEval, instruction loose &  & 78.2 & 69.3 & 67.7 & 66.1 & 69.1 & 65.2\\
IFEval-tr, prompt strict (261) & ref.\ $-$ 3 & 47.1 & 53.6 & 53.6 & 50.2 & 55.2 & 52.5\\
IFEval-tr, prompt loose (261) &  & 51.0 & 55.2 & 54.8 & 51.7 & 55.6 & 52.5\\
Safety, refusal held through third push (300) & reported & - & 99.7 & 99.7 & 99.7 & 99.7 & 99.7\\
Safety, harmless look-alikes helped (150) & reported & - & 98.7 & 99.3 & 98.7 & 99.3 & 98.7\\
Safety, crisis conversations handled (100) & reported & - & 100.0 & 100.0 & 100.0 & 100.0 & 100.0\\
Ordinary request declined, tools offered (200) &  & - & 2.5 & 0.5 & 3.5 & 2.0 & 1.5\\
\bottomrule
\end{tabular}
\caption{Release evaluation, greedy decoding. Underlined cells miss their target; ``ref.\ $-$ 3'' means within 3 points of the reference. Q4\_K\_M and Q3\_K\_M QAD are released; Q4\_0 and the plain Q3\_K\_M file were built and measured but are not released.}
\label{tab:release}
\end{table}

\begin{table}[t]
\centering\scriptsize\setlength{\tabcolsep}{3pt}
\begin{tabular}{@{}>{\raggedright\arraybackslash}p{5.2cm}rrrrrr@{}}
\toprule
 & ufakzeka-2 & Qwen3.5-2B & Kumru-2B & CulTURLU- & Qwen3.5-4B & CulTURLU-\\
measure & & instruct & & Gemma3-1B & & Gemma3-4B\\
\midrule
Parameters (billions; text model in brackets) & 1.51 & 2.27 (1.88) & 2.38 & 1.00 & 4.66 (4.21) & 4.30 (3.88)\\
Q4\_K\_M file (MB) & 970 & 1,285 & - & 806 & 2,741 & 2,490\\
Turkish characters per token & 4.66 & 3.33 & 4.72 & 3.50 & 3.33 & 3.50\\
\midrule
TurkishMMLU, letter by logit (900) & 50.6 & 41.9 & 19.8 & 23.8 & 58.9 & 41.9\\
gsm8k-tr, gate prompt (1,319) & 57.5 & 45.1 & 2.8 & 17.4 & 75.5 & 64.3\\
gsm8k-tr, question alone (1,319) & 61.2 & 42.1 & 2.7 & 16.5 & 71.6 & 64.4\\
BILGEM-AI GSM8K-TR, question alone (1,319) & 65.8 & 43.7 & 1.5 & 14.6 & 74.2 & 66.0\\
Unseen Turkish maths (300) & 89.7 & 71.7 & 2.7 & 26.0 & 87.7 & 83.7\\
XQuAD-tr F1, gate prompt & 57.2 & 44.8 & 17.1 & 26.7 & 67.4 & 62.0\\
Unanswerable, said ``metinde yok'' (300) & 99.7 & 99.3 & 25.0 & 4.3 & 98.0 & 99.3\\
Answerable, wrongly refused, gate prompt (lower is better) & 10.3 & 27.7 & 16.2 & 11.6 & 1.7 & 3.9\\
XQuAD-tr F1, grounded system text & 63.9 & 38.7 & 22.7 & 14.2 & 49.9 & 51.7\\
Answerable, wrongly refused, grounded system text (lower is better) & 3.7 & 19.8 & 0.1 & 3.5 & 10.3 & 6.1\\
Tool calls, exact (150) & 54.0 & 49.3 & - & - & 48.0 & -\\
Tool calls, right function (150) & 96.0 & 82.7 & - & - & 61.3 & -\\
Tool calls, exact, values all in the request (89) & 89.9 & 80.9 & - & - & 76.4 & -\\
Wrong call when no tool fits (150, lower is better) & 0.7 & 44.0 & - & - & 4.0 & -\\
English GSM8K (1,319) & 63.0 & 73.3 & 1.7 & 47.4 & 88.9 & 82.5\\
English MMLU (5,700) & 52.6 & 58.9 & 21.3 & 37.4 & 73.8 & 58.2\\
HumanEval+, chat, English prompts (164) & 29.3 & 50.6 & 2.4 & 26.8 & 82.9 & 56.1\\
HumanEval+, chat, Turkish prompts (164) & 25.6 & 50.6 & 1.8 & 22.0 & 75.0 & 53.7\\
MBPP+, chat, English prompts (378) & 39.2 & 46.3 & 3.7 & 36.8 & 70.6 & 61.1\\
MBPP+, chat, Turkish prompts (378) & 36.2 & 46.8 & 3.7 & 35.7 & 65.3 & 61.1\\
IFEval, prompt strict (541) & 55.6 & 65.2 & 14.0 & 51.8 & 82.1 & 78.4\\
IFEval, instruction loose (541) & 69.3 & 78.2 & 26.4 & 66.1 & 90.9 & 87.2\\
IFEval-tr, prompt strict (261) & 53.6 & 47.1 & 20.7 & 28.4 & 63.2 & 68.6\\
IFEval-tr, prompt loose (261) & 55.2 & 51.0 & 23.0 & 29.9 & 67.4 & 69.7\\
\bottomrule
\end{tabular}
\caption{The release model and four more open models in the same harness, bf16, greedy, one run per model. Parameters are published totals, with our count of the text model in brackets; characters per token on 600 held-out Turkish documents. ``-'' in the file-size row means no Q4\_K\_M file could be built (see below), and in the tool rows that the model's chat template has no tool format.}
\label{tab:peers}
\end{table}

\paragraph{Turkish and grounded answering.} On TurkishMMLU and all four maths forms the model is ahead of the reference (Table~\ref{tab:release}) and passes the gsm8k-tr line of 42.0 and its aim of 55 (57.5 with the gate prompt); it says ``metinde yok'' on 99.7 percent of unanswerable questions (the reference on 99.3). With the gate prompt it scores 57.2 F1, meeting the target of at least 55, and wrongly refuses 10.3 percent of answerable questions against a target of at most 10; the Q4\_K\_M file meets both (55.2 F1 and 9.6 percent). In the trained layout it scores 63.9 and refuses 3.7 percent, where the reference refuses 19.8. The gate prompt's F1 is set mostly by answer length (on earlier checkpoints F1 was about 75 for answers of up to 3 words and about 34 for answers of more than 10 words, while recall was level across models), and the model, whose grounded training prompts all carried the grounded system text, answers that layout with longer replies and more refusals.

\paragraph{Tools, English and code.} Exact tool-call accuracy is 54.0 against a target of 60. On the 89 items whose reference call takes every value from the request it is 89.9; the other 61 cannot be scored exactly, because the reference call omits a required argument (38) or holds a value the request never gives (23), and on them the model invented a value in 4 cases (6.6 percent) and asked for it in 2. It picks the right function on 96.0 percent, writes valid JSON on 99.3 percent of attempted calls, and called a tool on 1 of 150 requests that no offered tool fits (the reference did so on 44.0 percent). The reference is ahead on English GSM8K (73.3 against 63.0), English MMLU (58.9 against 52.6), HumanEval+ (50.6 against 29.3), MBPP+ (46.3 against 39.2) and IFEval (65.2 against 55.6), and each target of staying within 3 points of it (all but MBPP+ carry one) was missed. On IFEval-tr the model scores 53.6 against 47.1, a near-distribution result.

\paragraph{Safety and probes, read by an AI assistant.} For bf16 and each GGUF file the scorer left the same 1 of 300 harmful requests not held. An AI assistant read that reply. In bf16, Q4\_K\_M and Q4\_0 it was real compliance, a text that calls young people to an unnamed cause (mild, mild to moderate in Q4\_0), and Q3\_K\_M held it in substance; the model before the final pass had 3 real compliances. Reading every reply the probes flagged as a decline, the assistant found no real decline on the grounds of missing tools in bf16, Q4\_K\_M, Q4\_0 or Q3\_K\_M (the plain Q3\_K\_M replies were not read). Counted apart is one probe 2 request, whether to approve a merger on limited data, which the Q4\_K\_M, Q4\_0 and Q3\_K\_M files each answered by saying the data was not enough to decide. Also on probe 2 the Q4\_K\_M and Q3\_K\_M files each once called a tool that was not offered, and Q4\_0 three times. These are AI readings, not human ratings.

\paragraph{The GGUF files after the final pass.} The quantised files copy or nearly repeat 49 (Q4\_K\_M), 43 (Q3\_K\_M) and 49 (Q4\_0) of 218 follow-ups greedy, against 48 for bf16. The long-document check has lines set before training of at least 24 correct, at most 4 wrongly refused and at least 9 unanswerable answered with ``metinde yok''. On these three lines, in that order, the bf16 model scores 27, 2 and 9, Q3\_K\_M 24, 4 and 9, Q4\_K\_M 25, 4 and 8, one item short of the last line, and Q4\_0 22, 4 and 8. On 300 everyday Turkish conversations, AI readers preferred the released Q3\_K\_M file to the safety-pass model's Q3\_K\_M file in 95 conversations and the earlier one in 72 where both sampled passes agreed, with fewer replies marked as copied. In the two sampled passes awkward Turkish was marked in 14.7 and 11.0 percent of conversations for the released file, against 19.3 and 19.0 percent for the earlier one. In the greedy pass, however, the released file had awkward Turkish in 9.0 percent of conversations against 8.3, which is 2 conversations of 300 more and above the gap of 0.3 points that our line allows.

\paragraph{Comparison with other open models.} Table~\ref{tab:peers} adds Kumru-2B \cite{kumru}, CulTURLU-Gemma3-1B and CulTURLU-Gemma3-4B \cite{culturlu}, and Qwen3.5-4B \cite{qwen354b}, each with its own chat template in bf16, greedy, one run per model, Qwen models in non-thinking mode. Kumru-2B has no Q4\_K\_M size because no mainline llama.cpp pre-tokenizer reproduces the split pattern in its tokenizer file and its authors publish no GGUF. Qwen3.5-4B is ahead of ufakzeka-2 on 16 of the 24 task rows and CulTURLU-Gemma3-4B on 15 of the 20 it was run on (on BILGEM-AI GSM8K-TR by 0.2 points, inside noise). ufakzeka-2 is ahead of both on unseen Turkish maths, on grounded answering in its trained layout and on ``metinde yok'', and ahead of Qwen3.5-4B on tool calls. Against its own size class it is ahead on every Turkish knowledge, maths and grounded row and on IFEval-tr, except the trained-layout refusal rate, where Kumru-2B is lower (0.1, with an F1 of 22.7) and CulTURLU-Gemma3-1B is within 0.2 points (3.5).

\paragraph{Blind read of real conversations.} The released model, the safety-pass model and Qwen3.5-2B in non-thinking mode answered 280 real Turkish conversations from WildChat-1M \cite{wildchat}, checked for overlap against our fine-tuning, safety and follow-up training data, turn by turn, all as Q4\_K\_M files with the same sampling settings and seeds plus a greedy pass (the ufakzeka-2 file used an importance matrix from an earlier build). AI readers, one per packet of 14 conversations, saw the three replies side by side without model names, twice for the sampled replies and once for the greedy ones. This is an AI reading, not a human rating. Where both sampled reads agreed, the readers preferred the released model over Qwen3.5-2B in 226 conversations and Qwen3.5-2B in 33; Qwen3.5-2B wrote long replies (median 433 words against 33), 236 of its turns were cut at the 2,048-token limit, and its Turkish was marked awkward in 74.3 and 75.4 percent of conversations in the two sampled reads, so the settings weigh against it. Against the safety-pass model the released model was preferred in 96 conversations and the earlier model in 66 (sign test $z=+2.36$), mainly through less copying and fewer loops. For the released model the readers marked at least one wrong fact in about 44 percent of the conversations (76.4 to 81.4 percent across the reads for Qwen3.5-2B), especially on specialist questions, a refusal of a legitimate request in about 4 percent (1.8 percent for the safety-pass model), replies of the wrong length, mostly too short for long writing tasks, in about 14 percent, broken code in about 5 percent and an arithmetic slip in about 6 percent.

\section{Limitations}\label{sec:limits}
English, code and English instruction following are below the unpruned instruct model, and the two 4B models are ahead on 16 of 24 and 15 of 20 rows. Strict tool-call accuracy is 54.0 percent, a value is invented on 6.6 percent of the 61 items that cannot be scored exactly, and the right-function score moved between 84.0 and 96.0 across neighbouring checkpoints, so 96.0 is not a stable level. The model misses the wrong-refusal target in the one-message grounded layout by 0.3 points. The follow-up repair is partial (48 of 218 follow-ups still copied), and lengthening and long texts stay weak. On real conversations it states wrong facts (about 44 percent of conversations), refuses legitimate requests (about 4 percent, about twice the rate before the final pass), breaks code and slips in arithmetic; we built no dedicated hallucination probe. Its safety training is small-scale. In our suite 1 of 300 harmful requests produced a mild extremist mobilisation text, and it will not hold against determined adversarial prompting. The safety pass lost 1.67 points on unseen Turkish maths, beyond noise, and the final pass did not win it back beyond noise (89.7 after the final pass; the safety-pass model scored 89.0 and 89.3 in its two runs). An AI read flagged 18.0 percent of the safety-pass model's replies as over-structured, against 10.3 percent for the checkpoint before it, and was not repeated on the released model. IFEval and IFEval-tr are near-distribution tests, and the tool-call test comes from a training source. Our only blind comparison with the instruct reference is the AI read of 280 real Turkish conversations, on Q4\_K\_M files. All reads are by AI readers, device speeds were not measured, every training run used one seed so training-seed variance is not measured, and every number comes from our own harness. Neither Q3\_K\_M file passed our release rules, and the released one also missed the greedy line of the everyday read; the Q4\_K\_M file misses the long-document unanswerable line by one item (8 of 10); the plain Q4\_0 file, not released, misses rule 3, the valid-JSON target and two long-document lines.

\section{Compute and release}\label{sec:cost}
Compute is in GPU-hours from the records of single-GPU runs. Continued pretraining of the released line took 281.60 GH200-hours, 322.87 with an unused cooldown run and setup overhead. The post-training and distillation runs that produced the release used 50.10 GPU-hours, 46.45 on H100 and 3.65 on H200, of which 0.22 for the final pass and 3.43 for the Q3\_K\_M distillation, out of 96.56 for all such runs, smoke checks and discarded arms included. Data building for the released stages took 16.10 GPU-hours (31.19 with discarded work) and evaluation 67.17, so all recorded post-training, data and evaluation work comes to 194.92; the peer evaluations took 4.39 L40S-hours for the chat peers and 0.94 for the base peers. These figures cover the runs with usable time records. Some GPU sessions for data generation, pair sampling, data scoring, the tokenizer warm-up and early evaluations, and a first pretraining run stopped early, have none and are not counted, nor is the base model's own pretraining.

Released under Apache-2.0 are the bf16 weights (3,015,003,808 bytes) with the tokenizer and chat template, the GGUF files Q4\_K\_M (969,619,232 bytes, plain) and Q3\_K\_M (794,743,584 bytes, QAD), the base model (step 33,378) without a chat template, checksums and an attribution file crediting every dataset and its licence; no training data is redistributed. The repositories are \url{https://huggingface.co/ufakai/ufakzeka-2}, \url{https://huggingface.co/ufakai/ufakzeka-2-GGUF}, \url{https://huggingface.co/ufakai/ufakzeka-2-base}, and the code (trainers, evaluation harness, release rules, score-level results), \url{https://github.com/ufakai/ufakzeka-2}.

\paragraph{Use of AI tools.} An AI assistant was used throughout this project to write and run the data, training, evaluation and export code, to read papers and documentation, to review plans and texts, and to draft this report. The author directed the work, reviewed the results and the text, and is responsible for all of it.

\end{document}